\documentclass[10pt,twocolumn,letterpaper]{article}

\usepackage[margin=0.75in]{geometry}
\usepackage{times}
\usepackage{xspace}
\usepackage[dvipsnames]{xcolor}
\usepackage{graphicx}
\usepackage{amsmath,amssymb}
\usepackage{booktabs}
\usepackage[numbers,sort&compress]{natbib}
\usepackage[font=small]{caption}
\usepackage[font=footnotesize]{subcaption}
\usepackage[shortlabels,inline]{enumitem}
\usepackage{titlesec}
\titleformat{\section}{\large\bfseries}{\thesection}{0.6em}{}
\titleformat{\subsection}{\normalsize\bfseries}{\thesubsection}{0.6em}{}

\definecolor{todogreen}{RGB}{0,128,0}

\usepackage{tikz}
\usetikzlibrary{arrows.meta}

\usepackage[breaklinks,hidelinks]{hyperref}
\usepackage[capitalize]{cleveref}
\crefname{section}{Sec.}{Secs.}
\Crefname{section}{Section}{Sections}
\Crefname{table}{Table}{Tables}
\crefname{table}{Tab.}{Tabs.}

\let\revisiontextcolor\textcolor
\renewcommand{\textcolor}[2]{\ifstrequal{#1}{red}{#2}{\revisiontextcolor{#1}{#2}}}
\usepackage{etoolbox}

\title{\Large\bfseries LeDet: Low-Latency Event-Wise Detection of Small Objects}
\author{Feiyu Ji$^{1}$ \quad Tianxiang Huang$^{1}$ \quad Xiaojun Wei$^{1}$ \quad Lei Han$^{2}$ \\[0.4em]
Mengqi Ji$^{3}$ \quad Xiaokang Yang$^{1}$ \quad Xiaoyun Yuan$^{1}$ \\[0.8em]
\normalsize $^{1}$Shanghai Jiao Tong University \quad $^{2}$Tsinghua University \\
\normalsize $^{3}$Beihang University}
\date{}

\begin{document}
\maketitle
\begin{abstract}
Event cameras asynchronously capture brightness changes with high temporal resolution and low latency. Their temporal information can complement the limited spatial cues of small objects, helping distinguish sparse target responses from background activity and noise. However, unstructured event streams do not readily fit networks designed for frames or volumes. To address this mismatch, many existing methods group events into time bins, sacrificing the very advantages that set event cameras apart. We propose LeDet, a lightweight asynchronous framework for event-wise small-object detection. LeDet combines local temporal encoding and time-aware gated memory in a spatially sparse recurrent framework. The encoding captures timing cues at and around each event location, while the memory selectively retains historical evidence and integrates new observations. Each incoming event updates the memory, and an event-wise detection head maps the resulting feature directly to a prediction. Experiments on EV-UAV demonstrate that LeDet achieves 88.98\% IoU, surpassing the strongest baseline by 13.08 and 15.36 percentage points in IoU and ACC, respectively. With only 0.16M parameters, LeDet delivers predictions with a mean event-response latency of $22\,\mu\mathrm{s}$, over 1,000-fold lower than that of the fastest evaluated baseline configurations.
\end{abstract}

\section{Introduction}
\label{sec:intro}
\begin{figure}[t]
    \centering
    \includegraphics[width=\columnwidth]{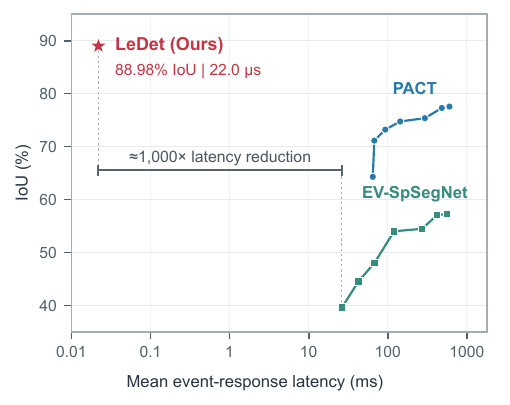}
\caption{Accuracy--latency comparison on EV-UAV. The baselines use window-based inference, with operating points varying the window duration and prediction interval. LeDet performs event-wise inference, achieving $88.98\%$ IoU at $22\,\mu\mathrm{s}$ mean event-response latency, with higher accuracy and over $1{,}000\times$ lower latency than both baselines.}
    \label{fig:teaser}
\end{figure}

Small object detection demands reliable decisions from only a few pixels~\cite{cheng2023towards,xu2022rfla}. In complex scenes, limited spatial cues make targets difficult to distinguish from background clutter and noise. Yet, event cameras open a promising avenue by asynchronously capturing brightness changes with high temporal resolution and low latency~\cite{4444573,gallego2022event}. Associating these sparse responses across time can strengthen weak target evidence, offering a path toward accurate and timely detection of small moving objects.

\textcolor{red}{However, asynchronous and unstructured event streams are not readily compatible with existing networks designed for frames or volumes~\cite{gehrig2023recurrent}.}
Small targets also generate sparse, intermittent responses that require temporal context for reliable detection~\cite{guo2026following}. Many methods accumulate events within temporal windows and process the events in each window jointly, using grid-based or point-cloud representations~\cite{gehrig2023recurrent,chen2025event,guo2026following}. This makes event processing tractable and provides contextual evidence, but ties prediction updates to window-level execution. \textcolor{red}{Waiting for events to accumulate therefore delays predictions and limits temporal responsiveness~\cite{hamaguchi2023hierarchical}.}

To address these challenges, we propose LeDet, a spatially sparse recurrent framework inspired by spatially-sparse linear attention (SSLA)~\cite{hao2026low} for event-wise small-object detection. LeDet combines local temporal encoding (LTE) and time-aware gated memory (TAGM) to integrate spatiotemporal evidence from weak, intermittent target responses. Within this framework, each incoming event updates only its associated local memory states, integrating new information with the history encoded in those states. Features read from the updated states are aggregated into a feature for the current event. The lightweight detection head operates solely on the current event feature, which already incorporates historical context, and outputs a prediction for that event. Consequently, both feature processing and prediction are triggered event by event, without waiting for a complete temporal window.

Experiments on EV-UAV demonstrate that LeDet achieves higher detection accuracy and lower event-response latency (Fig.~\ref{fig:teaser}), while using fewer parameters than the compared methods. Our main contributions are as follows:

\begin{itemize}

\item We present LeDet, an event-wise small-object detection framework in which each incoming event updates memory and receives a prediction from a lightweight detection head, enabling end-to-end asynchronous detection with low latency.

\item Within this framework, we introduce local temporal encoding and time-aware gated memory for efficient local spatiotemporal modeling, improving recognition of weak, intermittent target responses.

\item On EV-UAV, LeDet achieves $88.98\%$ IoU, exceeding the strongest baseline by $13.08$ percentage points with only $0.16$M parameters. Its mean event-response latency is $22\,\mu\mathrm{s}$, over $1{,}000$-fold lower than that of the fastest evaluated baseline configurations.

\end{itemize}

\section{Related Work}
\label{sec:related_work}

\subsection{Event-based Small Object Detection}
Existing event-based object detection methods can be broadly categorized into sparse and dense approaches. Sparse methods, including graph-based models~\cite{schaefer2022aegnn} and SNNs~\cite{su2023ems}, exploit sparse event representations or neural activity for efficient temporal modeling. Dense methods convert events into grid-based representations, such as event frames~\cite{chen2018pseudo}, time surfaces~\cite{verma2024etram}, and voxel grids~\cite{perot2020red}, for use with conventional detection networks. However, representation construction and computation over inactive regions can introduce additional overhead. Recent methods exploit event point clouds to capture spatiotemporal structure in sparse target responses. EV-SpSegNet formulates detection as event-wise segmentation to extract target trajectories~\cite{chen2025event}. SpTopoNet introduces topological constraints to promote trajectory continuity~\cite{he2026sptoponet}, while PACT uses motion-guided feature transport to improve temporal coherence under background interference~\cite{guo2026pact}. These segment-based methods primarily model relationships within collected event segments. In contrast, LeDet combines each incoming event with historical evidence retained in recurrent states to generate event-wise predictions.

\subsection{Asynchronous Event-based Neural Networks}
Asynchronous event-based networks exploit event sparsity to reduce computation and latency through incremental feature updates. Representative approaches include graph-based, sparse convolutional, and point-based models. Graph-based methods organize events into spatiotemporal graphs and update only the affected nodes~\cite{dalgaty2023hugnet,gehrig2024lowlatency,dampfhoffer2025graph}. Submanifold sparse convolutions preserve sparsity by restricting computation to active locations~\cite{messikommer2020asynchronous,santambrogio2024farsecnn}. Point-based methods encode events as spatiotemporal point sets and extract features using PointNet-inspired architectures~\cite{sekikawa2019eventnet,turrero2024alert}. Recent sequence models treat events as tokens and capture temporal dependencies through attention or state-space dynamics~\cite{kamal2023eventformer}. EventSSM~\cite{schone2024scalable} and S7~\cite{soydan2024s7} employ state-space models that support parallel training and recurrent inference. EVA~\cite{hao2026maximizing} uses linear attention for asynchronous feature extraction but retains a dense downstream backbone for detection. More recently, SSLA introduces a mixture-of-spaces state decomposition for spatially sparse recurrent updates~\cite{hao2026low}, together with a scatter-compute-gather procedure for efficient parallel training.

\section{Method}

\begin{figure*}[t]
\centering
\includegraphics[width=\textwidth]{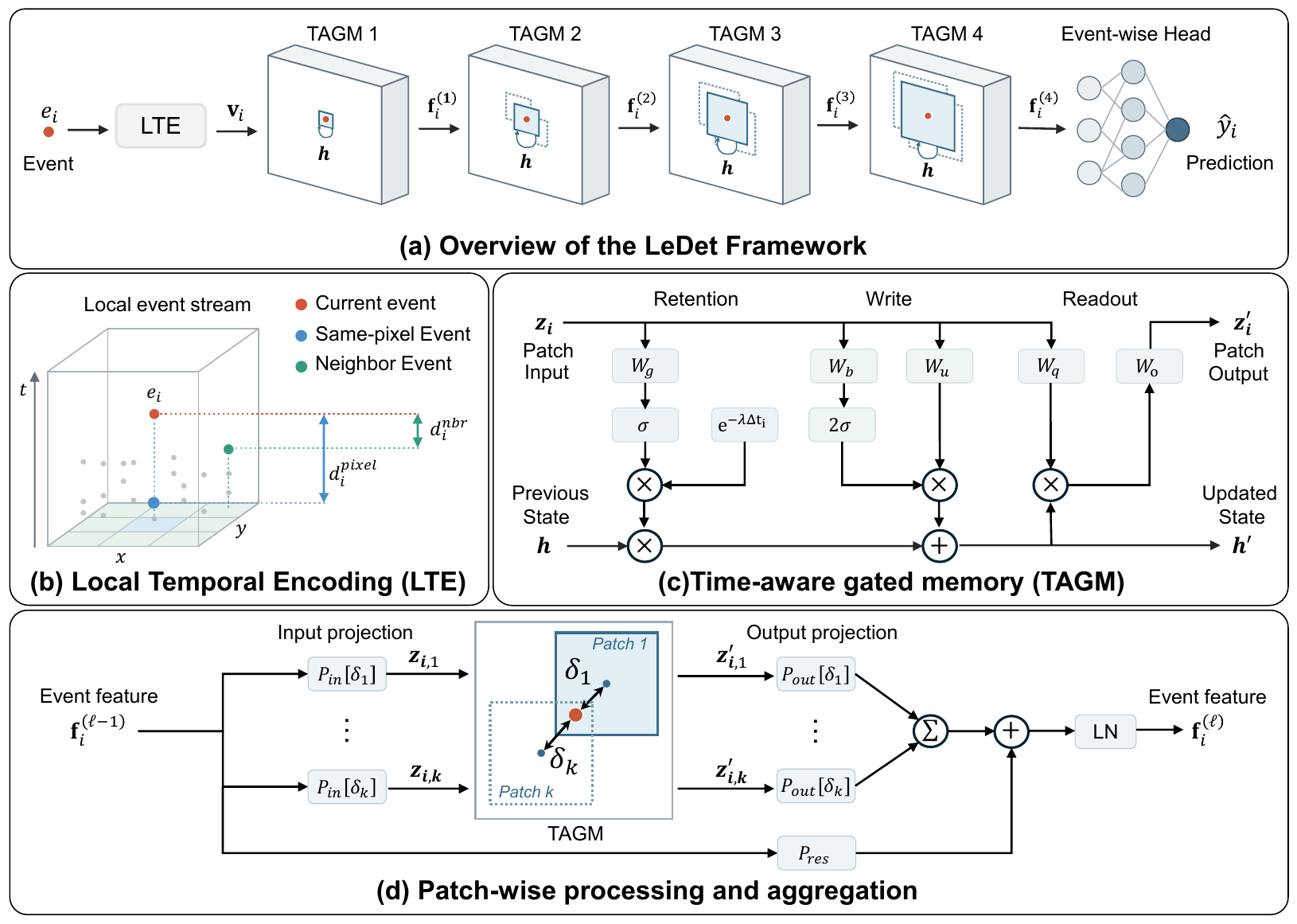}
\caption{Overview of LeDet's event-wise detection framework.
(a) Each event is encoded, processed by four time-aware gated memory (TAGM) layers, and assigned a foreground probability by a shared detection head. Only patches covering the event location are activated.
(b) Local temporal encoding (LTE) combines polarity with timing cues from the same pixel and its neighbors.
(c) Each activated patch updates its memory using event content and elapsed time, then outputs a feature.
(d) Position-aware projections map the input feature into patches and merge their outputs into the event feature passed to the next layer.}
\label{fig:framework}
\end{figure*}

\subsection{Framework Overview}

LeDet is an asynchronous framework for event-wise small-object detection, comprising local temporal encoding (LTE), four time-aware gated memory (TAGM) layers, and a shared detection head (Fig.~\ref{fig:framework}(a)). Each TAGM layer consists of a two-dimensional grid of overlapping TAGM patches, arranged like the local receptive fields of a convolutional layer. LTE first converts each incoming event into a feature (Fig.~\ref{fig:framework}(b)). As this feature passes through the TAGM layers, the event activates only patches covering its location. Each activated patch updates its memory and outputs a feature (Fig.~\ref{fig:framework}(c)). These patch features are merged into an event feature for the next TAGM layer (Fig.~\ref{fig:framework}(d)). Finally, the shared detection head maps the event feature output by the final TAGM layer to the current event's foreground probability, enabling event-wise predictions without waiting for a complete temporal window.

\subsection{Local Temporal Encoding}
\label{sec:temporal_encoding}
LTE captures recent activity at and around each event's location to provide temporal cues for distinguishing target events from background activity. We combine event polarity with two intervals: the time since the last event at the same pixel and the time since the most recent event among its neighbors (Fig.~\ref{fig:framework}(b)).

For an incoming event $e_i=(\mathbf{x}_i,t_i,p_i)$, where
$\mathbf{x}_i=(x_i,y_i)$, $t_i$, and $p_i$ denote its spatial coordinates,
timestamp, and polarity, respectively, we define the square neighborhood
\begin{equation}
    \mathcal{N}_r(\mathbf{x}_i)
    =
    \left\{
        (x,y)\in\Omega\setminus\{\mathbf{x}_i\}:
        \begin{array}{l}
            |x-x_i|\le r,\\
            |y-y_i|\le r
        \end{array}
    \right\},
\end{equation}
where $\Omega$ denotes the image domain. The neighborhood excludes the center pixel $\mathbf{x}_i$. Each event feature comprises polarity and temporal information, with the latter represented by two normalized intervals:
\begin{equation}
    \label{eq:temporal_intervals}
    \begin{aligned}
        d_i^{\mathrm{pixel}}
        &=
        \min\bigl((t_i-t_i^{\mathrm{pixel}})/\tau,\,1\bigr), \\
        d_i^{\mathrm{nbr}}
        &=
        \min\bigl((t_i-t_i^{\mathrm{nbr}})/\tau,\,1\bigr),
    \end{aligned}
\end{equation}
where $t_i^{\mathrm{pixel}}$ and $t_i^{\mathrm{nbr}}$ denote the timestamps of the most recent preceding events at $\mathbf{x}_i$ and within $\mathcal{N}_r(\mathbf{x}_i)$, respectively. The temporal scale $\tau>0$ sets the timescale of activity considered recent. Clipping longer gaps focuses the feature on timing differences among recent events rather than the duration of inactivity. When no preceding event is available, the corresponding normalized interval is set to $1$, so both stale and unavailable histories indicate no recent evidence.

We concatenate these two temporal intervals with event polarity to form the three-dimensional causal encoding
\begin{equation}
    \label{eq:event_encoding}
    \mathbf{v}_i
    =
    \left[
        d_i^{\mathrm{pixel}},
        \ p_i,
        \ d_i^{\mathrm{nbr}}
    \right],
\end{equation}
which is passed to the first TAGM layer for local recurrent processing.

\subsection{Time-Aware Gated Memory}
\label{sec:tagm}

The event features from LTE pass through four TAGM layers with progressively larger square patches to capture broader spatial context. In each layer, patches are arranged on a two-dimensional grid with a fixed spatial stride. Each patch maintains its own memory to accumulate evidence from weak, intermittent target responses, while patches within a layer share learnable parameters.

Fig.~\ref{fig:framework}(b--d) illustrates the processing flow from event encoding through TAGM patches to the aggregated event feature. For an event $e_i$ in patch $k$ centered at $\mathbf{o}_k$, let $\delta_k=\mathbf{x}_i-\mathbf{o}_k$ denote the 2D pixel offset from the patch center to the event. \textcolor{red}{At layer $\ell$, this offset selects a learned projection matrix that maps the incoming event feature $\mathbf{f}_i^{(\ell-1)}$ to the patch-local feature $\mathbf{z}_{i,k}$ (Fig.~\ref{fig:framework}(d)):}
\begin{equation}
    \mathbf{z}_{i,k}
    = \mathbf{P}_{\mathrm{in}}[\delta_k]\,\mathbf{f}_i^{(\ell-1)},
    \qquad \mathbf{f}_i^{(0)}=\mathbf{v}_i.
    \label{eq:patch_projection}
\end{equation}

Fig.~\ref{fig:framework}(c) shows how a single TAGM patch retains historical information, incorporates new evidence, and produces a feature for the current event. For this single-patch operation, we omit the patch index $k$ and write $\mathbf{z}_i$ for $\mathbf{z}_{i,k}$. We denote the patch's memory before and after the update by $\mathbf{h}$ and $\mathbf{h}'$, respectively. Inspired by the gated memory design of LSTM~\cite{hochreiter1997long,gers2000learning}, we design TAGM to combine content-dependent retention, explicit temporal decay, and adaptive writing.

\noindent \textbf{Historical retention.}
The fraction of the previous state retained in each channel depends on the current event feature and the time since the preceding event in the same patch. We combine a content-dependent gate $\mathbf{g}_i$ with a temporal decay factor $\mathbf{d}_i$:

\begin{equation}
    \mathbf{g}_i = \sigma\!\left(\mathbf{W}_g\mathbf{z}_i\right),
    \qquad
    \mathbf{d}_i = \exp\!\left(-\boldsymbol{\lambda}\Delta t_i\right),
    \label{eq:content_retention}
\end{equation}
where $\sigma$ is the sigmoid function, $\Delta t_i$ is the time since the preceding event in this patch, and $\boldsymbol{\lambda}>0$ denotes the learnable channel-wise decay rates. Their element-wise product $\mathbf{g}_i\odot\mathbf{d}_i$ gives the fraction of each state channel retained. Longer intervals reduce $\mathbf{d}_i$, attenuating the contribution of the previous state.

\textbf{Adaptive writing.}
\textcolor{red}{We project $\mathbf{z}_i$ into new evidence $\mathbf{u}_i$ with a learnable projection matrix $\mathbf{W}_u$.} A write gate $\mathbf{b}_i$ controls its contribution to memory using both the event feature and timing cues $\mathbf{c}_i$:
\begin{align}
    \mathbf{b}_i &= 2\sigma\!\left(
    \mathbf{W}_b[\mathbf{z}_i,\mathbf{c}_i] + \boldsymbol{\beta}_b
\right). \label{eq:write_gate}
\end{align}
Here, $[\mathbf{z}_i,\mathbf{c}_i]$ denotes the concatenation of the event feature and timing cues, $\mathbf{W}_b$ is the learned projection matrix for the write gate, and $\boldsymbol{\beta}_b$ is a learnable bias. The timing input is $\mathbf{c}_i=[\log(1+\Delta t_i/T),\,m_i]$, where $T$ sets the temporal scale. For a patch with a preceding event, $\Delta t_i$ is the elapsed time since that event and $m_i=1$. For its first event, no preceding timestamp exists, so we set $\Delta t_i=0$ and $m_i=0$. The indicator $m_i$ thus allows the gate to distinguish the first event in a patch from a subsequent event with a near-zero inter-event interval.

\noindent \textbf{State update and readout.}
The updated patch state combines retained history with the gated candidate:
\begin{equation}
    \mathbf{h}' = (\mathbf{g}_i\odot\mathbf{d}_i)\odot\mathbf{h} + \mathbf{b}_i\odot\mathbf{u}_i.
    \label{eq:tagm_update}
\end{equation}
For the current event, the patch outputs $\mathbf{z}_i'$ (Fig.~\ref{fig:framework}(c)):
\begin{equation}
    \mathbf{q}_i = \mathbf{W}_q\mathbf{z}_i,
    \qquad
    \mathbf{z}_i' = \mathbf{W}_o\!\left(\mathbf{q}_i\odot\mathbf{h}'\right).
    \label{eq:tagm_readout}
\end{equation}
Here, $\mathbf{q}_i$ provides readout weights computed from the current event. The element-wise product $\mathbf{q}_i\odot\mathbf{h}'$ rescales each memory channel, making the output depend on both stored history and the current event. The matrix $\mathbf{W}_o$ maps this weighted memory to the patch output.

The same event can activate several TAGM patches. As illustrated in Fig.~\ref{fig:framework}(d), we combine their outputs into a single feature for that event:
\begin{equation}
    \mathbf{f}_i^{(\ell)}
    = \operatorname{LN}\!\left(
        \mathbf{P}_{\mathrm{res}}\mathbf{f}_i^{(\ell-1)}
        + \sum_k \mathbf{P}_{\mathrm{out}}[\delta_k]\,\mathbf{z}'_{i,k}
    \right).
    \label{eq:patch_aggregation}
\end{equation}
The sum runs over all patches containing event $e_i$. For each patch $k$, the offset $\delta_k$ selects the output projection applied to $\mathbf{z}'_{i,k}$. The residual projection $\mathbf{P}_{\mathrm{res}}$ maps the incoming event feature to the layer's output dimension. After layer normalization (LN), $\mathbf{f}_i^{(\ell)}$ is passed to the next TAGM layer or, after the fourth layer, to the detection head.

\subsection{Event-Wise Detection and Inference}
\label{sec:architecture_inference}

A shared two-layer MLP maps each event's feature from the fourth TAGM layer to its foreground probability $\hat{y}_i$. During streaming inference, LeDet processes events in timestamp order, initializing recurrent states and stored event timestamps at the start of each sequence and retaining them across events. Each prediction thus depends only on the current event and preceding observations.

\section{Experiments}

\begin{table*}[t]
\centering
\caption{Comparison on EV-UAV. Async. denotes event-wise asynchronous inference.
        \textbf{Bold} and \underline{underlined} values indicate the best and second-best results, respectively.}
    \label{tab:evuav_comparison}
    \setlength{\tabcolsep}{4pt}
    \renewcommand{\arraystretch}{1.12}
    \resizebox{\textwidth}{!}{%
    \begin{tabular}{lcccccccc}
        \toprule
        Method
        & Publication
        & Event Rep.
        & Async.
        & IoU (\%) $\uparrow$
        & ACC (\%) $\uparrow$
        & $P_d$ (\%) $\uparrow$
        & $F_a$ ($10^{-4}$) $\downarrow$
        & Params. (M) $\downarrow$ \\
        \midrule

        SSD~\cite{liu2016ssd}
        & ECCV 2016 & Event Count & No
        & 25.31 & 28.56 & 26.31 & 486.63 & 25.2 \\

        Faster R-CNN~\cite{ren2017fasterrcnn}
        & TPAMI 2017 & Event Count & No
        & 26.93 & 29.68 & 27.39 & 689.68 & 41.2 \\

        Deformable DETR~\cite{zhu2021deformabledetr}
        & ICLR 2021 & Event Count & No
        & 30.35 & 33.63 & 31.64 & 631.37 & 39.8 \\

        YOLOv10-S~\cite{wang2024yolov10}
        & NeurIPS 2024 & Event Count & No
        & 32.55 & 33.39 & 32.18 & 589.67 & 7.3 \\

        \midrule

        EMS-YOLO~\cite{su2023ems}
        & ICCV 2023 & SNN & No
        & 36.77 & 42.92 & 50.68 & 112.36 & 3.3 \\

        Spike-YOLO~\cite{luo2024spikeyolo}
        & ECCV 2024 & SNN & No
        & 43.94 & 48.26 & 59.62 & 55.38 & 69.0 \\

        GET~\cite{peng2023get}
        & ICCV 2023 & Group Token & No
        & 40.31 & 48.91 & 60.73 & 46.35 & 18.4 \\

        RED~\cite{perot2020red}
        & NeurIPS 2020 & Voxel Grid & No
        & 35.99 & 45.54 & 53.76 & 102.27 & 24.1 \\

        RVT~\cite{gehrig2023rvt}
        & CVPR 2023 & Voxel Grid & No
        & 43.21 & 51.38 & 60.35 & 55.68 & 9.9 \\

        SAST~\cite{peng2024sast}
        & CVPR 2024 & Voxel Grid & No
        & 34.31 & 40.22 & 51.21 & 150.32 & 18.5 \\

        \midrule

        KPConv~\cite{thomas2019kpconv}
        & ICCV 2019 & Points & No
        & 48.19 & 57.28 & 68.59 & 16.32 & 50.1 \\

        RandLA-Net~\cite{hu2020randlanet}
        & CVPR 2020 & Points & No
        & 50.32 & 59.29 & 70.56 & 6.95 & \underline{1.2} \\

        COSeg~\cite{an2024coseg}
        & CVPR 2024 & Points & No
        & 51.89 & 60.93 & 71.32 & 9.21 & 23.4 \\

        EV-SpSegNet~\cite{chen2025event}
        & ICCV 2025 & Points & No
        & 55.18 & 65.02 & 77.53 & 1.63 & 4.0 \\

        SpTopoNet~\cite{he2026sptoponet}
        & CVPR 2026 & Points & No
        & 66.62 & 74.43 & 83.36 & 1.29 & 4.4 \\

        PACT~\cite{guo2026pact}
        & ECCV 2026 & Points & No
        & \underline{75.90}
        & \underline{80.05}
        & \underline{91.84}
        & \underline{0.76}
        & 2.9 \\

        \midrule

        \textbf{Ours}
        & \textemdash
        & Event Stream
        & \textbf{Yes}
        & \textbf{88.98}
        & \textbf{95.41}
        & \textbf{95.73}
        & \textbf{0.09}
        & \textbf{0.16} \\

        \bottomrule
    \end{tabular}%
    }
\end{table*}

\subsection{Experimental Setup}

\noindent\textbf{Dataset Preparation.}
We evaluate LeDet on EV-UAV, a benchmark for event-based small-object detection with event-level annotations. It contains 147 sequences spanning a range of UAV motions, backgrounds, and lighting conditions. At a sensor resolution of $346\times260$ pixels, targets occupy only $6.8\times5.4$ pixels on average. We follow the official split of 99 training, 24 validation, and 24 test sequences.

\noindent\textbf{Evaluation Protocol.}
Table~\ref{tab:evuav_comparison} compares LeDet with representative state-of-the-art methods. We use baseline results reported in the original EV-UAV benchmark paper and the respective method papers. Following the EV-UAV protocol, we compute intersection over union (IoU), accuracy (ACC), probability of detection ($P_d$), and false alarm rate ($F_a$). Detailed metric definitions are provided in the supplementary material. We select the LeDet checkpoint with the highest validation IoU and report its performance on the test set.

\noindent\textbf{Implementation Details.}
The four TAGM layers have output feature dimensions of $16$, $16$, $32$, and $32$ and square patch sizes of $1\times1$, $3\times3$, $5\times5$, and $7\times7$ pixels, respectively, with a stride of $1$ in both spatial dimensions. For LTE, we use a neighborhood radius $r=1$ and normalize the two inter-event intervals in Eq.~\eqref{eq:temporal_intervals} with $\tau=100\,\mathrm{ms}$. For the patch-local interval in the TAGM write gate, we use the same scale ($T=\tau$). We initialize all entries of $\boldsymbol{\lambda}$ to $(500\,\mathrm{ms})^{-1}$. The shared detection head is a $32\rightarrow32\rightarrow1$ MLP with a GELU hidden activation and a sigmoid output.

To account for the imbalance between foreground and background events, we train LeDet end-to-end with weighted binary cross-entropy:
\begin{equation}
    \mathcal{L} = -\frac{1}{N}\sum_{i=1}^{N}
    \left[
        \alpha y_i\log\hat{y}_i
        + (1-y_i)\log(1-\hat{y}_i)
    \right],
    \label{eq:seg_loss}
\end{equation}
where $N$ is the number of events in the training sequence, $y_i\in\{0,1\}$ is the ground-truth event label, and $\alpha=10$ is the positive-class weight. We train for 50 epochs on an NVIDIA A800 GPU with one sequence per batch. We use AdamW with weight decay $10^{-4}$ and a cosine learning rate schedule starting at $10^{-3}$. We apply horizontal and vertical flips independently to each training sequence, each with probability $0.5$.

During training and evaluation, all patch-local memory states are initialized to zero at the start of each sequence and updated as events arrive, without intermediate resets. At inference, foreground probabilities are thresholded at $0.9$ to obtain binary event-wise predictions. 

\begin{figure}[t]
    \centering
    \includegraphics[width=\columnwidth]{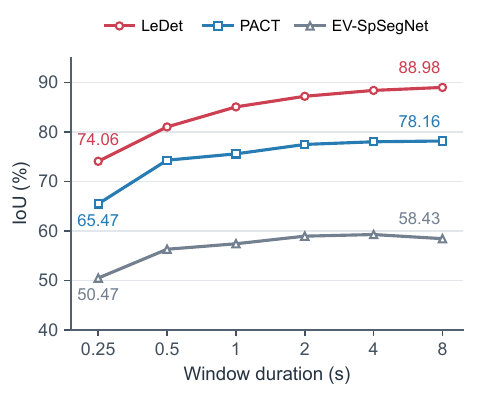}
    \caption{IoU across window durations on EV-UAV.}
    \label{fig:window_duration}
\end{figure}

\begin{figure*}[t]
    \centering
    \includegraphics[width=\textwidth]{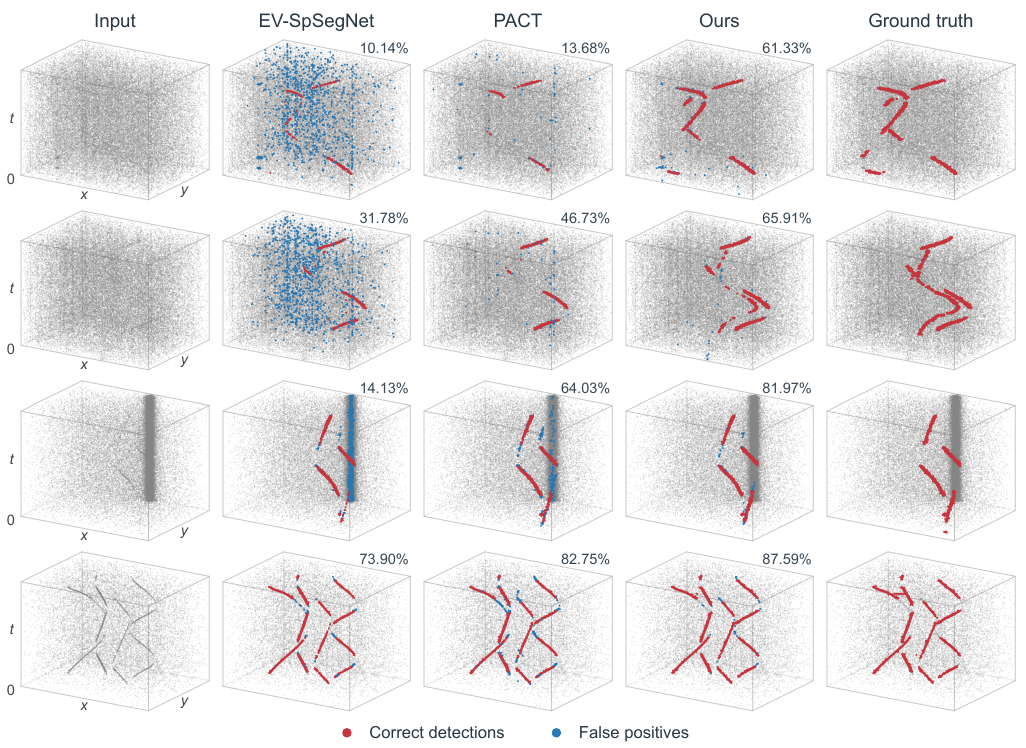}
    \caption{Qualitative comparison on EV-UAV in $x$--$y$--$t$ space; each row is an 8-second sequence. Red: detected target events (all target events in ground truth); blue: false positives; gray: subsampled input events. Values are per-sequence IoU (\%).}
    \label{fig:qualitative_comparison}
\end{figure*}

\subsection{Comparison with State-of-the-Art Methods}

\noindent\textbf{Overall Performance.}
Table~\ref{tab:evuav_comparison} shows that LeDet achieves the best performance across all four evaluation metrics on EV-UAV with only 0.16M parameters. Compared with PACT, the strongest baseline in the table, LeDet improves IoU by 13.08 percentage points to 88.98\% and increases the probability of detection, accompanied by a nearly order-of-magnitude reduction in $F_a$.

Fig.~\ref{fig:qualitative_comparison} compares LeDet with EV-SpSegNet and PACT through spatiotemporal event visualizations. LeDet recovers more of the curved target trajectories than PACT, which detects only fragments of these trajectories. It also produces fewer false positives than EV-SpSegNet, particularly along the dense vertical band of background events.

\begin{figure*}[t]
    \centering
    \includegraphics[width=\textwidth]{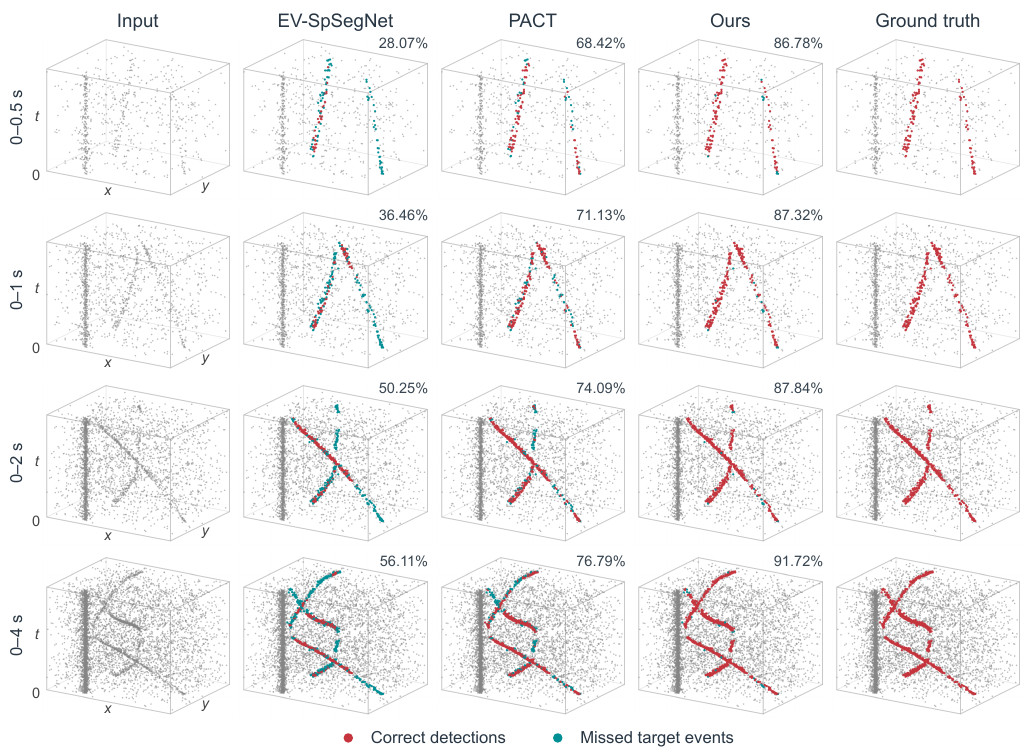}
    \caption{Qualitative comparison on one EV-UAV sequence with $0.5$-, $1$-, $2$-, and $4$-second windows (top to bottom) sharing a start time. Red/teal: detected/missed target events; gray: subsampled input events. Ground-truth targets are red. Values are IoU (\%) over the displayed region.}
    \label{fig:window_qualitative}
\end{figure*}

\noindent\textbf{Performance across Window Durations.}
We test whether LeDet detects weak targets in short windows and how accuracy changes with window duration. To this end, we evaluate LeDet, EV-SpSegNet, and PACT using fixed weights on non-overlapping test windows at six durations ($0.25$--$8$ seconds), with each window processed independently. LeDet's memory states and stored event timestamps are reset for each window. We report a single IoU over all test events for each window duration.

With $0.5$-second windows, LeDet achieves $81.00\%$ IoU, exceeding the $78.16\%$ achieved by PACT with $8$-second windows (Fig.~\ref{fig:window_duration}). LeDet's IoU increases with longer windows and remains higher than that of both baselines at every evaluated duration.

Fig.~\ref{fig:window_qualitative} compares windows of different lengths starting at the same time in one test sequence. LeDet recovers most target events along both trajectories with a $0.5$-second window and obtains more complete trajectories with longer windows. EV-SpSegNet still misses substantial target segments with a $4$-second window, while PACT misses parts of the sparser right trajectory in the $0.5$-second window.

\subsection{Streaming Accuracy--Latency Analysis}
We compare LeDet with EV-SpSegNet and PACT on EV-UAV using the same hardware. The platform comprises an Intel Core i7-14700K CPU, 64\,GB RAM, and an NVIDIA RTX 4090 GPU. \textcolor{red}{Test events are replayed according to their original timestamps.} For each event $e_i$, its response latency is $L_i=t_i^{\mathrm{out}}-t_i^{\mathrm{arr}}$. Here, $t_i^{\mathrm{arr}}$ and $t_i^{\mathrm{out}}$ denote when the event and its prediction become available in host memory, respectively. We report the mean latency over all test events.

\begin{figure*}[t]
    \centering
    \includegraphics[width=\textwidth]{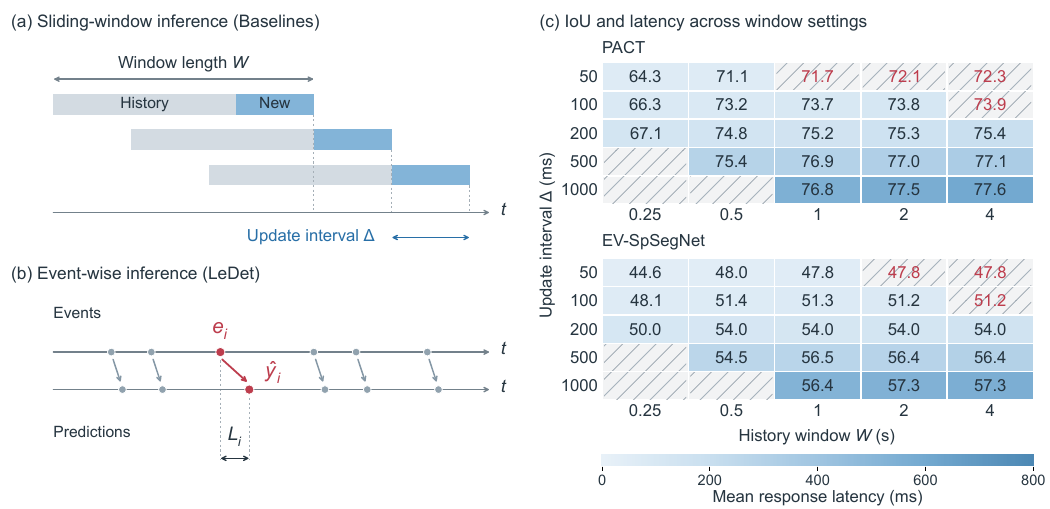}
    \caption{Inference protocols and sliding-window results on EV-UAV.
    (a) Sliding-window inference for baselines, with history length $W$ and update interval $\Delta$.
    (b) Event-wise inference for LeDet, where $L_i$ denotes the response latency of event $e_i$.
    (c) Results for PACT and EV-SpSegNet: cell values report IoU (\%), while colors indicate mean event-response latency (ms) on a shared linear scale. Hatched cells indicate configurations with $\Delta>W$ or those that cannot sustain the scheduled update rate.}
    \label{fig:latency_analysis}
\end{figure*}

EV-SpSegNet and PACT take event segments as input, so we evaluate them on continuous streams using sliding windows with history length $W$ and update interval $\Delta$ (Fig.~\ref{fig:latency_analysis}(a)). Every $\Delta$ seconds, each method processes the preceding $W$ seconds of events and returns predictions for events arriving within the latest $\Delta$ seconds. A larger $W$ provides more temporal context and can improve detection accuracy, but increases per-update computation time. A smaller $\Delta$ reduces scheduled waiting but requires more frequent inference, increasing the computational load. We sweep $W \in \{0.25, 0.5, 1, 2, 4\}$ seconds and $\Delta \in \{50, 100, 200, 500, 1000\}$ milliseconds, with $\Delta \leq W$. We exclude configurations whose per-update processing time exceeds $\Delta$, as they cannot maintain the specified update schedule. In contrast, LeDet processes incoming events directly and produces event-wise predictions (Fig.~\ref{fig:latency_analysis}(b)). It does not require periodic updates at interval $\Delta$, avoiding the associated waiting latency. 

\textcolor{red}{Fig.~\ref{fig:latency_analysis}(c) shows the effects of history length $W$ and update interval $\Delta$ on the window-based baselines. Longer history windows raise computation latency, while larger update intervals introduce more waiting latency. Configurations whose per-update processing time exceeds $\Delta$ cannot sustain the scheduled update rate and are marked by red IoU values. Fig.~\ref{fig:teaser} summarizes the accuracy--latency trade-off using representative configurations on each baseline's Pareto frontier, where higher IoU is accompanied by higher latency. PACT achieves up to $77.56\%$ IoU at a mean response latency of $601.84$\,ms, while EV-SpSegNet achieves up to $57.27\%$ IoU at $561.41$\,ms. LeDet achieves $88.98\%$ IoU with a mean event-response latency of $22\,\mu\mathrm{s}$, more than $1{,}000$ times lower than either baseline's fastest displayed configuration. These results highlight the low-latency advantage of event-wise detection.}

\begin{table}[t]
    \centering
    \caption{Ablation study on EV-UAV.}
    \label{tab:component_ablation}

    \small
    \renewcommand{\arraystretch}{1.18}
    \setlength{\tabcolsep}{2pt}

    \begin{tabular*}{\columnwidth}{
        @{\extracolsep{\fill}} l c c c c @{}
    }
        \toprule
        Variant
        & IoU(\%)$\uparrow$
        & ACC(\%)$\uparrow$
        & $P_d$(\%)$\uparrow$
        & $F_a$($10^{-4}$)$\downarrow$ \\
        \midrule

        w/o neighbor interval
        & 88.38 & 94.74 & 95.58 & 0.087 \\

        w/o same-pixel interval
        & 87.90 & 94.69 & 95.50 & 0.094 \\

        w/o LTE
        & 87.89 & 94.24 & 94.78 & 0.089 \\

        \midrule

        w/o temporal decay
        & 88.11 & 95.14 & \textbf{95.75} & 0.094 \\

        w/o adaptive writing
        & 88.56 & 94.42 & 94.97 & \textbf{0.081} \\

        w/o TAGM
        & 87.59 & 93.98 & 94.80 & 0.085 \\

        \midrule

        Patches $[1,3,3,3]$
        & 82.44 & 92.18 & 93.92 & 0.166 \\

        Patches $[1,1,1,1]$
        & 48.55 & 72.21 & 89.94 & 0.872 \\

        \midrule

        Full model
        & \textbf{88.98}
        & \textbf{95.41}
        & 95.73
        & 0.093 \\

        \bottomrule
    \end{tabular*}
\end{table}

\subsection{Ablation Studies}

We examine local temporal encoding (LTE), time-aware gated memory (TAGM), and TAGM patch size on EV-UAV. All variants are trained from scratch with the same training protocol and prediction head. The full model achieves the highest IoU and ACC (Table~\ref{tab:component_ablation}). \textcolor{red}{Removing the same-pixel or neighbor interval reduces IoU by $1.08$ and $0.60$ percentage points, respectively. Removing both intervals while retaining polarity and TAGM's temporal cues reduces IoU to $87.89\%$, supporting the benefit of local temporal encoding.} Within TAGM, removing either temporal decay or adaptive writing also lowers IoU. The w/o TAGM variant removes both mechanisms but retains the recurrent memory and its content-dependent retention gate $\mathbf{g}_i$, reducing IoU by $1.39$ percentage points. Disabling adaptive writing yields the lowest false alarm rate ($F_a$), but also lowers the probability of detection ($P_d$). Reducing TAGM patch sizes from $[1,3,5,7]$ to $[1,3,3,3]$ lowers IoU by $6.54$ percentage points, while setting all TAGM patch sizes to $1\times1$ lowers IoU to $48.55\%$. Increasing TAGM patch size lets each memory integrate evidence from a wider neighborhood, improving target detection. Together, these results support the combined use of temporal encoding, time-aware memory, and spatial context for reliable event-wise small-object detection.

\section{Discussion and Conclusion}

\textcolor{red}{LeDet achieves accurate small-object detection directly from the raw event stream, without windows in time and without frames in space: each incoming event updates a local memory that accumulates historical evidence and triggers its own prediction through a lightweight shared detection head. In this way, LeDet fully leverages the advantages of event cameras over frame cameras --- high temporal resolution and low latency. More broadly, visual perception has long relied on frames, and even asynchronously captured events are typically stacked into frames and grouped into windows; a growing body of work, including LeDet, reveals the potential of processing events in their native form. With lower data redundancy, lighter computation, faster response, and richer temporal information than frames retain, native event-based visual perception and processing represent one promising direction for future breakthroughs.}
{\small
\bibliographystyle{ieeenat_fullname}
\bibliography{main}
}
\clearpage
\renewcommand{\thesection}{S\arabic{section}}
\renewcommand{\theequation}{S\arabic{equation}}
\setcounter{section}{0}
\setcounter{equation}{0}
\section*{Supplementary Material}

\section{Evaluation Metrics}
\label{sec:supp_metrics}
We follow EV-UAV~\cite{chen2025event}. The definitions below reflect its public evaluator\footnote{\href{https://github.com/ChenYichen9527/EV-UAV/blob/main/utils/eval.py}{Official EV-UAV evaluation code}.}.

\noindent\textbf{Event segmentation.}
Let $\mathrm{TP}$, $\mathrm{FP}$, and $\mathrm{FN}$ count correctly detected foreground events, background events predicted as foreground, and missed foreground events, respectively. Then
\begin{equation}
\mathrm{IoU}=\frac{\mathrm{TP}}{\mathrm{TP}+\mathrm{FP}+\mathrm{FN}},
\qquad
\mathrm{ACC}=\frac{\mathrm{TP}}{\mathrm{TP}+\mathrm{FN}}.
\end{equation}
ACC in this evaluator is foreground-event recall, rather than accuracy over all foreground and background events.

\noindent\textbf{Localization.}
For each target instance in a temporal bin, detection succeeds when its foreground-event recall is at least $\eta$. With $N_{\mathrm{det}}$ detected instances and $N_{\mathrm{obj}}$ annotated instances across bins,
\begin{equation}
P_d=\frac{N_{\mathrm{det}}}{N_{\mathrm{obj}}}.
\end{equation}
False-positive background events are projected onto the image grid within each bin. Their 8-connected components count as false alarms. With $N_{\mathrm{FA}}$ such components, $M$ effective localization frames, image width $W$, and height $H$,
\begin{equation}
F_a=\frac{N_{\mathrm{FA}}}{MWH}.
\end{equation}
The public configuration uses $50\,\mathrm{ms}$ bins and $\eta=10^{-4}$\footnote{\href{https://github.com/ChenYichen9527/EV-UAV/blob/main/configs/evisseg_evuav.yaml}{Official EV-UAV configuration}.}. IoU, ACC, and $P_d$ are reported as percentages; $F_a$ is tabulated in units of $10^{-4}$.

%
%

\end{document}